\documentclass[journal]{IEEEtran}

\usepackage{amsmath,amsfonts,bm}

\def\eqref#1{equation~\ref{#1}}

\def\1{\bm{1}}

\DeclareMathAlphabet{\mathsfit}{\encodingdefault}{\sfdefault}{m}{sl}
\SetMathAlphabet{\mathsfit}{bold}{\encodingdefault}{\sfdefault}{bx}{n}

\usepackage[numbers,sort&compress]{natbib}
\usepackage{hyperref}
\usepackage{url}
\usepackage{tikz}
\usepackage{graphicx}
\usetikzlibrary{positioning,arrows.meta,fit}
\usepackage{booktabs}
\usepackage{enumitem}
\title{Out of Book: Predicting Human Chess Moves When Opening Theory Disappears}
\author{Maria Rigaki and Sebastian Garcia\\
{\normalsize Department of Computer Science, Faculty of Electrical Engineering, Czech Technical University in Prague\\
\texttt{maria.rigaki@fel.cvut.cz}, \texttt{sebastian.garcia@agents.fel.cvut.cz}}%
\thanks{This work has been submitted to the IEEE for possible publication. Copyright may be transferred without notice, after which this version may no longer be accessible.}%
}
\begin{document}

\maketitle

\begin{abstract}
Models trained on millions of online chess games can predict which move a human player of a given rating will choose. Standard chess, however, rewards memorization of opening theory, making it unclear how well these models generalize beyond familiar openings. We study this question in Chess960, a variant that randomizes the starting position of the pieces behind the pawns, reducing the usefulness of memorized opening lines. This setting allows us to examine whether better in-distribution prediction translates into better zero-shot transfer and adaptation. Comparing the same Lichess players in both variants, we find that Maia-3 predicts Chess960 moves markedly worse, with perplexity 1.6 to 1.9 times as high. Larger versions of the model predict standard chess better but Chess960 worse. This reversal is concentrated in the first 10 plies (five moves by each player), which standard evaluations exclude. Despite poorer zero-shot transfer, larger models adapt better: the largest model, fine-tuned on 256 Chess960 training games, outperforms the smallest model, fine-tuned on 65,536 games. Improvements extend to new players and previously unseen starting positions, with little loss in standard chess prediction. We introduce held-out test sets as a benchmark for human-move prediction beyond familiar openings.
\end{abstract}


\section{Introduction}
Models that predict human behavior can exploit regularities of the environments in which people act. Larger models may exploit these regularities more effectively, but does better prediction in the training distribution imply better prediction under distribution shift? And if a larger model transfers worse, does it also adapt worse given a small amount of data from the new distribution?

Chess provides a setting in which to study these questions. Unlike chess engines, human-move models predict which moves players of a given rating tend to choose rather than which moves are best \citep{mcilroy2020maia1,tang2024maia2}. Such models are used to build human-like opponents, coaching tools, and models of individual players, and these applications are usually developed for standard chess.

In standard chess, the starting position never changes, and many players memorize opening lines. A model trained on standard games can therefore improve its predictions by learning which lines players at each rating tend to follow. It is unclear how much of this improvement transfers beyond familiar openings. Standard evaluations exclude the first 10 plies, or half-moves, although opening theory often extends further. Excluding these early positions may also conceal differences in how models generalize when the starting position changes.

Chess960, also known as Fischer Random Chess, was proposed to reduce the role of memorized opening preparation. The pawns remain in their standard positions, while the pieces behind them are rearranged identically for both players. The king must stand between the rooks and the bishops on opposite-colored squares, allowing 960 starting positions, including the standard one. Most rules remain unchanged, except for castling, which must accommodate different starting squares for the king and rooks. A model trained on standard chess therefore encounters unfamiliar early positions and castling moves, as well as potentially different positions later in the game. A fair comparison must also account for differences in players, ratings, and time controls.


Chess960 provides a structured distribution shift for studying learned human behavior models: the task, the players, and most rules remain the same, while the fixed starting position is removed. This setting allows us to examine the relationship among in-distribution performance, zero-shot transfer \citep{miller2021accuracy}, sample-efficient adaptation \citep{hernandez2021scaling}, and forgetting \citep{ramasesh2022effect}. It also lets us examine whether standard evaluation protocols conceal generalization failures. The availability of recorded human decisions, player ratings, and exact game histories makes controlled comparisons possible.


We study Maia-3~\citep{monroe2026chessformer}, a state-of-the-art model that predicts human moves conditioned on player rating and is available in three sizes. We use Lichess games in which the same players play both standard chess and Chess960 at the same time control, and ask three research questions:
\begin{itemize}[nosep]
    \item \textbf{RQ1 (zero-shot transfer)}: How well does a model trained to predict human moves in standard chess predict the moves of the same players in Chess960? Does better prediction in standard chess translate into better prediction in Chess960?
    \item \textbf{RQ2 (generalization failures)}: Where in the game does prediction break down, and how much of the gap reflects the model rather than the players? How does it depend on model size and on similarity to the standard starting position, and to what extent do standard evaluation protocols reveal these failures?
    \item \textbf{RQ3 (adaptation)}: Do models that transfer better also adapt better? How much Chess960 data is needed to improve prediction for new players and unseen starting positions, and what does adaptation cost in standard chess?
\end{itemize}

We answer these questions with two experiments: a comparison of frozen models on same-player games matched by month, time control, color, and ply, and a fine-tuning study on Chess960 blitz games. Held-out tests measure adaptation to new players and unseen starting positions, as well as forgetting in standard chess. Our contributions are:
\begin{enumerate}[nosep]
    \item \textbf{A reversal in model-size rankings under distribution shift.} In a controlled comparison of the same players across standard chess and Chess960, all three released Maia-3 models predict Chess960 markedly worse, with perplexity 1.6 to 1.9 times as high. The larger models predict standard chess better but Chess960 worse. This disadvantage is concentrated in the first 10 plies, where the gap exceeds that of an engine-based baseline even at matched predictor quality, and it increases as the starting position becomes less similar to the standard one. An evaluation that excludes these plies, as current human-move prediction benchmarks do, does not reveal this reversal.
    \item \textbf{Poorer zero-shot transfer but better sample-efficient adaptation.} Despite being the weakest Chess960 predictor before fine-tuning, the largest model becomes the strongest after adaptation. Fine-tuning on only 256 Chess960 training games allows the 79M model to outperform the 5M model fine-tuned on 65,536 games. The improvements extend to players and starting positions not seen during fine-tuning, with less than one percentage point of accuracy lost in standard chess under our adaptation protocol.
    \item \textbf{A benchmark for generalization in human-move prediction.} We introduce held-out Chess960 tests with seen and unseen starting positions and players absent from the fine-tuning data. We provide reference results for frozen and fine-tuned models in three sizes, along with a standard chess test to measure forgetting, to be released with code\footnote{\url{https://anonymous.4open.science/r/chess960-maia-code-5767/}} and weights.
\end{enumerate}

\section{Related Work}
\label{sec:related}

\paragraph{Predicting human moves in standard chess.}
Maia \citep{mcilroy2020maia1} predicts the moves of Lichess players with a separate network for each rating band and matches human moves far more often than chess engines do. Maia-2 uses a single model conditioned on both players' ratings \citep{tang2024maia2}, Allie models whole games with a transformer and a small amount of search \citep{zhang2025allie}, and Maia-3, whose released checkpoints we study, reports the highest move-matching accuracy to date \citep{monroe2026chessformer}. More recent models incorporate time and game history \citep{kumar2026otter} or combine a human policy with search \citep{carlson2026matilda}. Other work adapts predictions to individual players \citep{mcilroy2022individual,tang2026learning}, or combines a human-move model with search \citep{jacob2022modeling}. We study adaptation to a change in the rules rather than to a new person.

\paragraph{Chess960 and other variants.}
The closest study of human behavior is that of \citet{salant2025memory}. In their first Chess960 games, experienced players prefer opening moves they know from standard chess over equally good alternatives, and this ``memory premium'' is larger when the starting position is closer to the standard one. Their results describe human choices, whereas we study how well a model predicts them. Machine-learning work on Chess960 has examined the playing strength and generalization of engines and language models \citep{ruoss2024amortized,meszaros2025ood,schultz2025mastering}, as well as their recognition of chess concepts \citep{lomasov2025conceptual}. \citet{ruoss2024amortized} report substantially lower playing strength in Chess960 than in standard chess for a transformer trained on engine evaluations, but do not evaluate human-move prediction. Changes to the rules \citep{tomasev2020assessing} and individual Chess960 starting positions \citep{barthelemy2025complexity} can differ in difficulty, which our comparisons do not control for. CrazyAra learned from human Crazyhouse games \citep{czech2020crazyhouse}, but without rating input and for playing strength rather than prediction. To our knowledge, no prior work has evaluated or fine-tuned a rating-conditioned human-move model on Chess960.

\paragraph{Models of human choice.}
Behavioral game theory models how people depart from optimal play \citep{camerer2003behavioral} and compares such models by their likelihood on held-out human decisions \citep{wright2017predicting}. A common choice is the logit or quantal-response model, in which people choose each action with a probability that increases with its value \citep{mckelvey1995quantal}. Our Stockfish-based baseline is such a model with engine evaluations as values, and a rating-conditioned move predictor can be seen as a learned model of the same kind.

\paragraph{Generalization under distribution shift.}
Three findings from machine learning lead to expectations that we test. Models that are more accurate on their training distribution are usually also more accurate after a distribution shift \citep{miller2021accuracy}, larger pretrained models tend to need less data when fine-tuned on a new task \citep{hernandez2021scaling}, and they forget less of their original task \citep{ramasesh2022effect}.

\section{Methodology}

\begin{figure*}[t]
\begin{center}
\resizebox{\textwidth}{!}{
\definecolor{gapcol}{HTML}{7B5EA7}   
\definecolor{adaptcol}{HTML}{4F7C82} 
\definecolor{evalcol}{HTML}{A67C3D}  
\begin{tikzpicture}[
    font=\footnotesize,
    every node/.append style={execute at begin node={\hyphenpenalty10000 \exhyphenpenalty10000 }},
    col/.style={draw=#1, fill=#1!12, very thick, rounded corners=3pt,
                align=center, inner sep=6pt, text width=4.6cm, minimum height=2.5cm},
    tag/.style={font=\scriptsize\bfseries, text=#1},
    model/.style={draw=black!60, fill=white, rounded corners=3pt, align=center,
                  inner sep=4pt, text width=2.9cm},
    arrow/.style={-{Stealth[length=2mm]}, thick, black!70},
    score/.style={-{Stealth[length=2mm]}, thick, black!55},
    lab/.style={fill=white, inner sep=1.5pt, font=\scriptsize, text=black!65}]

\node[draw=black!60, rounded corners=3pt, align=center, inner sep=5pt, text width=15.8cm]
  (source) at (5.4, 3.0)
  {\textbf{Lichess rated games} between human players, each cut before either player's clock falls below 30 seconds};

\node[tag=gapcol]   at (0.0, 2.05) {MEASURE THE GAP (RQ1, RQ2)};
\node[tag=adaptcol] at (5.4, 2.05) {ADAPT (RQ3)};
\node[tag=evalcol]  at (10.8, 2.05) {EVALUATE (RQ3)};

\node[col=gapcol, anchor=north] (matched) at (0.0, 1.8)
  {\textbf{Same-player games}\\[2pt]
   The same players in standard chess and Chess960, paired by month, time control, color, and ply\\[2pt]
   Baselines: uniform, Stockfish};

\node[col=adaptcol, anchor=north] (train) at (5.4, 1.8)
  {\textbf{Fine-tuning data}\\[2pt]
   Chess960 blitz games, 256 to 65,536 (nested), with standard games in every batch\\[2pt]
   \textbf{Validation data}\\ learning rate and checkpoint};

\node[col=evalcol, anchor=north] (tests) at (10.8, 1.8)
  {\textbf{Held-out tests}\\[2pt]
   New players, with seen starting positions, unseen starting positions, or standard chess\\[2pt]
   Allie test set (2022)};

\foreach \n in {matched, train, tests}
  \draw[arrow] (source.south -| \n.north) -- ([yshift=4mm]\n.north);

\foreach \x in {2.7, 8.1} {
  \draw[dashed, black!45, thick] (\x, 1.85) -- (\x, -0.75);
  \node[rotate=90, font=\scriptsize, text=black!55, fill=white, inner sep=1pt] at (\x, 0.55) {no shared players};
}

\fill[black!5, draw=black!40, rounded corners=4pt] (1.65, -2.45) rectangle (9.15, -1.15);
\coordinate (models-w) at (1.65, -1.8);
\coordinate (models-e) at (9.15, -1.8);
\node[model] (frozen) at (3.4, -1.8) {\textbf{Frozen Maia-3}\\5M, 23M, 79M};
\node[model] (ft)     at (7.4, -1.8) {\textbf{Fine-tuned Maia-3}\\5M, 23M, 79M};
\draw[arrow] (frozen.east) -- (ft.west);
\draw[arrow, draw=adaptcol] (train.south) -- (5.4, -1.8);

\draw[score] (models-w) -| node[lab, pos=0.25] {scored on} (matched.south);
\draw[score] (models-e) -| node[lab, pos=0.25] {scored on} (tests.south);
\end{tikzpicture}}
\end{center}
\caption{Data design. All data come from rated Lichess games and are split into three groups that do not share any players. The same-player games measure the gap between the variants (RQ1, RQ2). The fine-tuning and validation data adapt the models (RQ3), and the held-out tests evaluate the adaptation. Frozen and fine-tuned models are scored on both the same-player games and the held-out tests. Supplementary Table~S2 gives the sizes of all data sets.}
\label{fig:data-design}
\end{figure*}
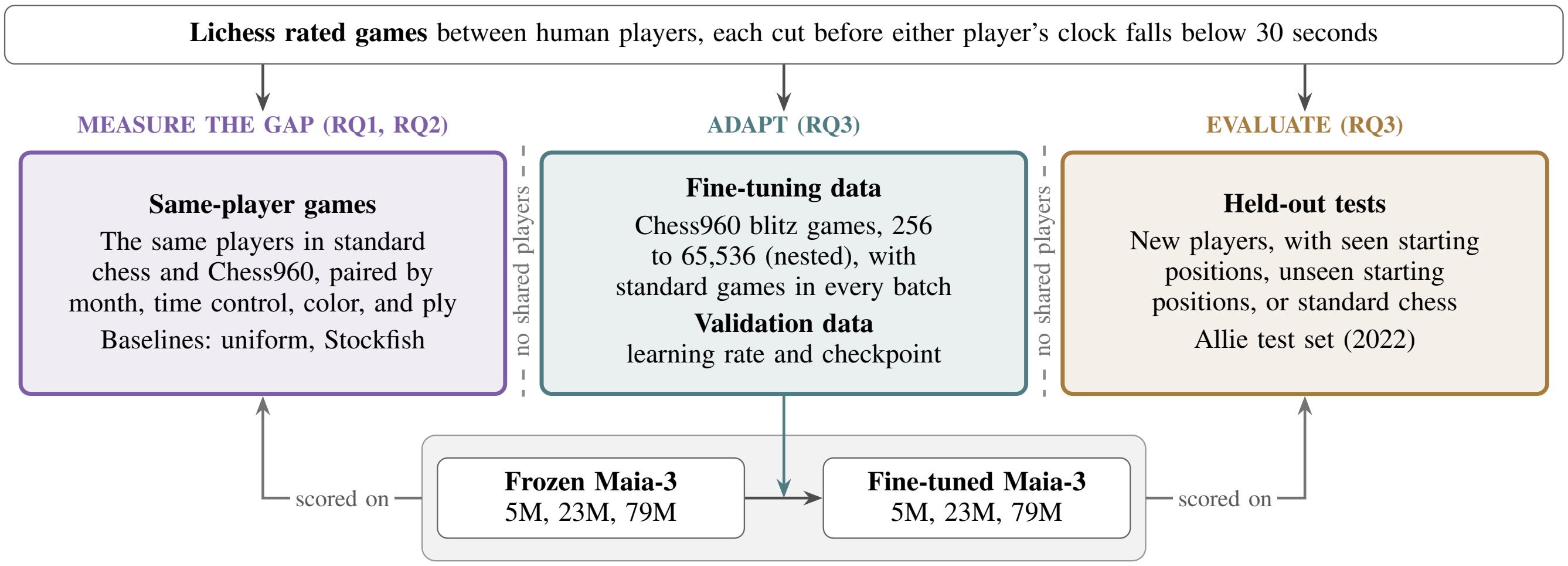

\subsection{Task and metrics}
\label{sec:task}
We study human move prediction, a supervised classification task over the legal moves of a position. Given a position from a real game, the model outputs a probability distribution over the legal moves, and we compare it with the move the player actually made. As in Maia-3, the model is conditioned on the current position, the seven preceding positions of the game, and the ratings of the player to move and of the opponent. The ratings matter for our comparison because Lichess keeps separate rating pools for standard chess and Chess960. A player rated 1800 in one variant need not have the same skill as a player rated 1800 in the other, so we use each variant's own ratings and never treat equal ratings across variants as equal skill. Because the gap between the variants depends strongly on the stage of the game, we measure that stage in plies. 


We report two measures. Top-1 accuracy is the share of positions where the model's most probable legal move is the move the player made. It is the standard measure used in prior work on human move prediction. Its best possible value is well below 100\%, because players with the same rating do not always choose the same move. Also, in the same positions, there may exist more than one equally good move. We also report perplexity, the exponential of the mean negative log-probability of the human move, after renormalizing the model's output over the set of legal moves. Lower perplexity means the model assigns higher probability to the moves people actually play. A model that assigns equal probability to $k$ moves that always include the human move has perplexity $k$. When we compare Chess960 with standard chess, we report the ratio of the two perplexities, where 1 means no difference.

How positions are averaged also affects the results. A test contains many positions from each game and several games from some players, so a plain mean over positions gives most weight to players with many or long games. Our main estimates, therefore, \textit{weight each player equally}: we first average within each game, then over each player's games, and finally across players, yielding performance estimates for a typical player. For perplexity, we average the negative log-probabilities in this way and exponentiate the result. In contrast, Maia-3 reports position-weighted means, in which \textit{every position counts equally}. In Table~\ref{tab:maia3-protocol} we use this weighting for comparison, with all plies and after excluding the first 10 plies of each game. Unless stated otherwise, we report player-weighted results.

\subsection{Models and the Chess960 castling mapping}
\label{sec:models}
We study Maia-3 \citep{monroe2026chessformer} because it is the most accurate published model for human moves and because it is available in three sizes (5M, 23M, and 79M parameters), allowing us to examine the role of model size. Maia-3 is a transformer that represents each of the 64 board squares as a token and assigns a probability to every possible move, conditioned on the inputs described in Section~\ref{sec:task}. It does not search. It was trained on standard chess blitz games played on Lichess between January 2023 and July 2025. All our standard games were played after this period, except for the Allie test set from 2022, which does not overlap with it either. Our Chess960 games start in July 2025, and Maia-3 was not trained on any Chess960 games.

Maia-3 describes each move by its starting and ending squares, and its outputs were built for standard chess, where castling is a two-square king move. In Chess960, castling is written as the king moving to the square of its rook, so it has no natural output. We map every Chess960 castling move to an existing output, so the architecture is unchanged. When the king and rook start on their standard squares, we use the standard castling output. Otherwise, we use the output for a move from the king's square to the rook's square. No other legal move uses that output, since it would capture a piece of the same color, so the mapping is one-to-one. For the frozen models, these outputs were never trained as castling moves, so their castling predictions are an extrapolation. This is one reason they rarely predict castling in Chess960 (Section~\ref{sec:rq2}), and fine-tuning can learn these outputs.

To make sure that our inference code reproduces the original model, we evaluated the three released checkpoints on the Allie test set \citep{zhang2025allie}, the standard chess benchmark used by \citet{monroe2026chessformer}. The authors released the test games but not the list of scored positions, so we reconstructed it by excluding the first 10 plies and all positions after either player's clock first falls below 30 seconds. Our reconstruction scores 876,695 of the 884,049 positions reported by \citet{monroe2026chessformer} and reaches top-1 accuracies of 55.45\%, 56.57\%, and 57.08\% for the 5M, 23M, and 79M models, compared with the reported 55.4\%, 56.6\%, and 57.1\%. The original list of scored positions was not released, so we cannot attribute the remaining 0.8\% difference to the number of positions. The Maia-3 paper describes the opening filter as removing the first 10 moves, but its number of positions is consistent with removing 10 plies, as described in the Allie paper.

\subsection{Data}
\label{sec:data}
All games come from the public Lichess database \citep{lichess_database}, which releases every rated game played on the site. Because we model human play, we use rated games between human players only and remove games from accounts with a bot title. We also remove games that cannot be replayed and games with missing ratings. Moves made under severe time pressure are noisy and say little about how a player chooses moves, so, as in the Allie benchmark, we stop using a game at the first position after which either player's clock shows less than 30 seconds. We use three kinds of data, one for each part of the study: same-player games to measure the gap, fine-tuning data to adapt the models, and held-out tests to evaluate them. Figure~\ref{fig:data-design} gives an overview, and Supplementary Table~S2 lists the sizes of all data sets.

\paragraph{Same-player games.} A direct comparison of all standard games with all Chess960 games would mix the effect of the variant with differences in who plays it, at which time controls, and at which ratings. For RQ1 and RQ2, we therefore compare the same players in both variants. We sample players who played both standard chess and Chess960 in August 2026. For each such player, we pair a standard game with a Chess960 game from the same month, with the same time control, and with the player on the same color. Within each pair, we compare only the player's own moves at the same plies in both games, up to the end of the shorter game, so that both variants contribute the same stages of the game. These games and all their players are excluded from all fine-tuning and validation data.

\paragraph{Fine-tuning data.} For RQ3, we use Chess960 blitz games in five nested training sets of 256, 1,024, 4,096, 16,384, and 65,536 games. Each set contains the previous one, so differences along the learning curve come from the added games rather than from a different sample. The first 16,384 games come from September 2025, March 2026, and August 2026, and the remaining games come from December 2025 and from February, April, and July 2026. In addition, a fixed set of 8,192 standard blitz games supplies the standard positions that we mix into every training batch. Separate sets of 512 Chess960 and 512 standard games serve as validation data for choosing the learning rate and the checkpoint.

\paragraph{Held-out tests.} The tests measure generalization to new players and to new starting positions, and how much standard chess is lost. Players are assigned to training or test partitions by a hash of their username, and no player in any test, including the opponents of scored players, appears in our training or validation data, in the same-player games, or in another test. Some test players may have appeared in Maia-3's own training data, so ``new players'' refers to our fine-tuning data. The test with seen starting positions contains Chess960 games whose starting positions all appear in the largest training set, so it measures generalization only to new players. The test with unseen starting positions uses 103 starting positions not seen in the training set, so it measures generalization to new players and positions. The standard test measures forgetting. The Chess960 tests come from eight months between July 2025 and September 2026 that are not used for training, and the standard test comes from September 2026. Supplementary Section~S1 describes which moves are scored, and Supplementary Table~S2 gives the sizes. We introduce the three tests as a benchmark (Supplementary Section~S2). We also use the public Allie test set of standard blitz games from 2022 \citep{zhang2025allie}, both to compare our results with those reported for Maia-3 and as a second measure of forgetting.

\subsection{Experiments}
\label{sec:experiments}
\paragraph{RQ1: same-player comparison of frozen models.}
RQ1 asks whether a model trained on standard chess predicts the same players less well in Chess960. We answer it with the three frozen models and the two baselines, scored on the same-player games at all three time controls. Comparing the three sizes shows whether better prediction in standard chess carries over to Chess960. We also score the three fine-tuned models on the same games, as a reference for how much of the gap fine-tuning removes (Section~\ref{sec:rq3}). Blitz is our main setting, and the rapid and classical games check whether the results depend on the time control. The main outcome is the ratio of the model's perplexity on the player's Chess960 moves to its perplexity on the paired standard moves. Within each pair, the player, the time control, and the stage of the game are the same on both sides of the comparison. Pairs and players are weighted as described in Section~\ref{sec:task}, so the ratio compares the two equal-player perplexities. A ratio above 1 means that the model predicts the player's Chess960 moves less well. We report top-1 accuracy as a secondary outcome.

\paragraph{RQ2: where the gap arises.}
RQ2 asks where the gap comes from, and we answer it with four questions. The first three use the blitz part of the same-player games. The first question is where in the game the gap occurs. We compute the ratio separately for game stages: plies 1--10, 11--20, 21--30, 31--40, and 41 onward. The second question is what goes wrong in the opening, and we examine castling, the move whose output changes the most in Chess960 (Section~\ref{sec:models}). In positions where castling is legal, we compare the probability that the model assigns to castling with how often players actually castle. We also compute the ratio for each predictor on paired moves in which neither position allows castling, to see how much of the gap remains when castling is disallowed.

The third question is whether the gap reflects the model or the players. Part of the gap could come from the players, for example, if they choose less consistently in Chess960, or from the positions, if Chess960 positions offer more reasonable moves. Such a gap would affect any predictor. We therefore compare the gap of Maia-3 with those of two baselines that know nothing about human play beyond the rules and engine evaluations, so they cannot have memorized how people play standard openings. The first assigns equal probability to every legal move, so its gap only reflects differences in the number of legal moves. The second scores every legal move with Stockfish~19 \citep{stockfish} at 100,000 nodes per move and converts the scores into move probabilities, with one sensitivity parameter for each rating band, fitted on validation positions not used for evaluation. The part of Maia-3's gap that exceeds theirs points to the learned model. Because a weak predictor's ratio is pulled toward 1, and the Stockfish-based baseline predicts human moves much worse than Maia-3, we also make frozen Maia-3 less confident by increasing its temperature until its standard-chess perplexity matches that of the Stockfish-based baseline, and compare the ratios again. Supplementary Section~S1 gives the search settings, the score conversion, and the fitting procedure.

The fourth question is how the gap depends on model size and on the starting position, and whether the standard evaluation protocol reveals it. Here we use the held-out tests, which are much larger than the same-player games. We compare the three frozen model sizes over all plies and after excluding the first 10 plies, as in the Maia-3 evaluation. To check that the difference between sizes is not solely due to differences in confidence, we also compare them after fitting a single temperature per model to the validation data, using two measures that do not depend on confidence: the rank of the human move among the legal moves and top-5 accuracy. Following \citet{salant2025memory}, we measure how similar a starting position is to the standard one by the number of White pieces behind the pawns that stand on their standard squares, and compare the sizes in plies 1--10 at each level of similarity.

\paragraph{RQ3: fine-tuning.}
\label{sec:rq3methods}
To measure how much Chess960 data a model needs, we fine-tune each of the three model sizes on each of the five nested Chess960 training sets, with game counts ranging from 256 to 65,536, yielding one learning curve per size. We fine-tune all parameters with the AdamW optimizer, a constant learning rate of $3\times10^{-6}$, and weight decay of 0.01. We use blitz games, the time control used for Maia-3, so that our results can be compared with it.

Fine-tuning on a new task can reduce performance on the original one. We call the loss in standard chess prediction after fine-tuning \textit{forgetting}, and we measure it against the same model before fine-tuning. Forgetting thus refers to the original task, standard chess, and not to games from an earlier time period. We limit forgetting in two ways. First, each update (one optimizer step) uses 24 Chess960 positions and 8 positions from the standard training games, a proportion we fixed in advance, so the model keeps practicing standard chess while it learns Chess960. In an earlier experiment with the 5M model, fine-tuning on Chess960 positions alone led to excessive loss of standard chess predictive performance. Mixing in lowered standard-chess perplexity by 3.5\%. Second, we select checkpoints under a constraint. During each run, we evaluate the model on the validation data at fixed intervals and keep the checkpoint with the lowest Chess960 validation perplexity among checkpoints whose standard validation perplexity is at most about 5\% higher (a factor of $e^{0.05}$) than the model's own frozen version. This is early stopping on the new task, with a limit on how much worse the model may become on the original task. We measure forgetting on two standard tests that were not used for fine-tuning: our standard test, from the month after the standard training games, and the Allie test set from 2022.

The learning rate was chosen on validation data, as described in Supplementary Section~S1. Runs on the three smallest training sets are limited to 60,000 updates, and runs on the two largest are limited to 150,000, so that the largest set is seen about once. Supplementary Table~S1 lists all settings.

\paragraph{Statistical analysis}
Our estimates describe players, so we resample players rather than positions. Positions from the same player are not independent, and treating them as independent would make the confidence intervals too narrow. We weight each player equally (Section~\ref{sec:task}), draw 2,000 resamples with replacement, and recompute the estimate on all positions of the drawn players. The middle 95\% of these values gives the interval shown as error bars. The resampling unit differs by data set: individual players in the same-player games, groups of players linked by shared games in the held-out tests, and games on Allie, which has no player identifiers. To compare two models, we use the same resamples and compute their difference within each one. Pairing the resamples accounts for the dependence between predictions on the same positions. We consider a difference statistically distinguishable from zero when its 95\% bootstrap interval excludes zero.

\section{Results}
\subsection{The same players are harder to predict in Chess960 (RQ1)}
\begin{figure*}[t]
\begin{center}
\includegraphics[width=0.85\textwidth]{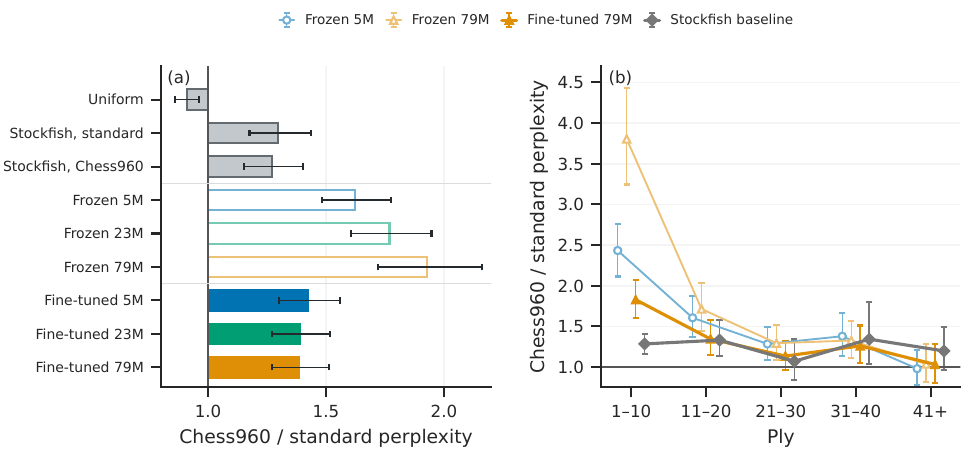}
\end{center}
\caption{Ratio of Chess960 to standard perplexity on the same-player blitz games (192 pairs from 93 players). Values above 1 mean Chess960 moves are predicted worse than standard moves. (a) All plies. Gray bars are baselines, outlined bars are frozen models, and filled bars are models fine-tuned on 65,536 Chess960 games. (b) By game stage, for frozen 5M and 79M, fine-tuned 79M, and the Stockfish-based baseline fitted on standard chess. Error bars are 95\% player bootstrap intervals.}
\label{fig:gap}
\end{figure*}

Frozen Maia-3 predicts the same players, but clearly less well, in Chess960 than in standard chess. The three frozen models predict the player's move correctly in 54\% to 56\% of standard positions, but only in 40\% to 43\% of Chess960 positions (Supplementary Table~S3). Their perplexity is 1.6 to 1.9 times as high in Chess960 (Figure~\ref{fig:gap}a). Because the comparison uses the same players, the same time control, and the same plies, this difference does not come from who plays Chess960 or how fast they play. It also does not come from our castling mapping, and it is not explained by the rating inputs, which come from separate rating pools in the two variants (Supplementary Section~S1). The gap also appears in rapid and classical games (Table~S4).

Figure~\ref{fig:gap}a shows the ratio of Chess960 to standard perplexity on these games for the frozen Maia-3 models at all three sizes, for the same models after fine-tuning, and for the two baselines (Section~\ref{sec:experiments}). The uniform baseline has a ratio of 0.91, because Chess960 positions offer slightly fewer legal moves on average. The Stockfish-based baseline has a smaller gap than Maia-3, and the larger frozen models have a larger one. Section~\ref{sec:rq2} examines both. Fine-tuning on Chess960 games reduces the ratio of every model size to about 1.4 (Section~\ref{sec:rq3}).

\subsection{The gap is concentrated in the opening (RQ2)}
\label{sec:rq2}
Figure~\ref{fig:gap}b splits the same-player comparison by game stage. The gap is largest in the first 10 plies, where players make their first moves from an unfamiliar starting position and standard opening theory does not apply. There, the perplexity of frozen 5M is 2.4 times as high in Chess960 as in standard chess, and that of frozen 79M is 3.8 times as high. The ratio falls quickly as the game goes on. The gap does not end with the plies that the standard evaluation removes. In plies 11--20, the ratio is still 1.61 for frozen 5M and 1.71 for frozen 79M, compared with 1.33 for the Stockfish-based baseline, whereas fine-tuned 79M (1.35) is already at the level of the baseline. From ply 21 on, the ratio lies between about 1.0 and 1.4 for all predictors, so a smaller gap remains later in the game, similar in size to that of the Stockfish-based baseline. This is consistent with later Chess960 positions, which can differ in piece placement and pawn structure, being harder to predict for any predictor.

Castling is one concrete reason for the opening gap (Supplementary Figure~S1). Players often castle early in the game. In standard chess, the frozen models predict castling about as often as players actually castle. Chess960 castling can start from different king and rook squares than in standard chess, and the model was not trained on these nonstandard castling moves. In positions where castling is legal, the frozen models therefore give it a probability of only 2.4\% to 2.8\%, while players castle in 11.9\% of these positions. After fine-tuning, 79M predicts castling at 11.1\%, close to the observed rate. Castling explains only a small part of the gap, however. When we leave out all paired moves in which either position allows castling, the ratios barely change: 1.53 for frozen 5M and 1.87 for frozen 79M, compared with 1.62 and 1.93 over all moves, and 1.34 for fine-tuned 79M. The larger frozen models keep their larger gap, so the size effect does not come from castling alone.

The Stockfish-based baseline also finds Chess960 moves harder to predict, with a ratio of 1.27 to 1.30 over all plies (Figure~\ref{fig:gap}a). In the opening, however, its ratio is only 1.29, compared with 2.4 to 3.8 for frozen Maia-3, and later in the game the two are similar (Figure~\ref{fig:gap}b). When we raise the temperature of frozen Maia-3 until its standard-chess perplexity matches that of the baseline, its opening ratio is 1.45 for 5M and 1.60 for 79M. For both, the paired 95\% interval of the difference from the baseline's 1.29 excludes zero. The excess opening gap of Maia-3 is largest for the largest model, consistent with learned regularities of standard openings. The Stockfish baseline predicts human moves much worse than Maia-3 overall (Supplementary Table~S3), so it cannot tell how much of the smaller gap later in the game is due to the players and how much due to the model.

\begin{table*}[t]
\caption{Top-1 accuracy (in percent) and perplexity of all models, counting every position equally. The upper block uses all plies. The lower block excludes the first 10 plies, as in the Maia-3 evaluation, whose Allie benchmark is defined this way. Our standard test is the held-out standard-chess test (6,144 games). Standard and Chess960 results come from different games and players.}
\footnotesize
\label{tab:maia3-protocol}
\begin{center}
\small
\setlength{\tabcolsep}{4pt}
\begin{tabular}{lrrrrrrrr}
\toprule
& \multicolumn{2}{c}{\bf \begin{tabular}[b]{@{}c@{}}Allie\\ (standard)\end{tabular}} & \multicolumn{2}{c}{\bf \begin{tabular}[b]{@{}c@{}}Our standard\\ test\end{tabular}} & \multicolumn{2}{c}{\bf \begin{tabular}[b]{@{}c@{}}Chess960, seen\\ starting positions\end{tabular}} & \multicolumn{2}{c}{\bf \begin{tabular}[b]{@{}c@{}}Chess960, unseen\\ starting positions\end{tabular}} \\
\multicolumn{1}{c}{\bf \begin{tabular}[b]{@{}c@{}}Model\end{tabular}} & \multicolumn{1}{c}{\bf \begin{tabular}[b]{@{}c@{}}Top-1\end{tabular}} & \multicolumn{1}{c}{\bf \begin{tabular}[b]{@{}c@{}}Perplexity\end{tabular}} & \multicolumn{1}{c}{\bf \begin{tabular}[b]{@{}c@{}}Top-1\end{tabular}} & \multicolumn{1}{c}{\bf \begin{tabular}[b]{@{}c@{}}Perplexity\end{tabular}} & \multicolumn{1}{c}{\bf \begin{tabular}[b]{@{}c@{}}Top-1\end{tabular}} & \multicolumn{1}{c}{\bf \begin{tabular}[b]{@{}c@{}}Perplexity\end{tabular}} & \multicolumn{1}{c}{\bf \begin{tabular}[b]{@{}c@{}}Top-1\end{tabular}} & \multicolumn{1}{c}{\bf \begin{tabular}[b]{@{}c@{}}Perplexity\end{tabular}}
\\ 
\midrule
\multicolumn{9}{l}{\it All plies} \\
\midrule
Frozen 5M & -- & -- & 54.98 & 3.92 & 47.82 & 5.33 & 47.40 & 5.44 \\
Frozen 23M & -- & -- & 55.85 & 3.78 & 47.25 & 5.48 & 47.01 & 5.56 \\
Frozen 79M & -- & -- & {\bf 56.22} & {\bf 3.73} & 47.17 & 5.67 & 46.86 & 5.75 \\
\midrule
Fine-tuned 5M & -- & -- & 54.67 & 3.97 & 49.80 & 4.81 & 49.22 & 4.96 \\
Fine-tuned 23M & -- & -- & 55.72 & 3.81 & 50.84 & 4.60 & 50.28 & 4.75 \\
Fine-tuned 79M & -- & -- & 56.13 & 3.76 & {\bf 51.36} & {\bf 4.51} & {\bf 50.75} & {\bf 4.65} \\
\\[-6pt]
\multicolumn{9}{l}{\it After the first 10 plies (Maia-3 testing procedure)} \\
\midrule
Frozen 5M & 55.45 & 3.88 & 55.82 & 3.82 & 51.92 & 4.59 & 51.50 & 4.68 \\
Frozen 23M & 56.57 & 3.71 & 56.88 & 3.67 & 52.67 & 4.46 & 52.35 & 4.54 \\
Frozen 79M & {\bf 57.08} & {\bf 3.64} & {\bf 57.30} & {\bf 3.61} & 52.95 & 4.44 & 52.53 & 4.51 \\
\midrule
Fine-tuned 5M & 54.83 & 3.97 & 55.52 & 3.87 & 52.99 & 4.33 & 52.44 & 4.45 \\
Fine-tuned 23M & 56.18 & 3.78 & 56.70 & 3.70 & 54.18 & 4.13 & 53.66 & 4.24 \\
Fine-tuned 79M & 56.56 & 3.72 & 57.17 & 3.64 & {\bf 54.79} & {\bf 4.04} & {\bf 54.15} & {\bf 4.15} \\
\bottomrule
\end{tabular}
\end{center}
\end{table*}

Larger models worsen the opening problem, and Table~\ref{tab:maia3-protocol} makes this clearest when the two blocks are compared. The upper block counts all plies. There, the larger frozen models predict standard chess better than the frozen 5M, but Chess960 worse. On the test with seen starting positions, for example, the perplexity of the frozen 79M model is 5.67, and that of the frozen 5M model is 5.33. With equal player weights, as in our main estimates, the reversal is similar (6.91 compared with 6.06). Temperature scaling does not eliminate the reversal. With one temperature per model fitted to the validation data, the player-weighted perplexity of the frozen 79M on this test remains 13\% higher than that of the frozen 5M. Measures that do not depend on confidence show the same: frozen 79M ranks the human move lower among the legal moves on average and has about a 4-percentage-point lower top-5 accuracy. The lower block excludes the first 10 plies, similarly to the Maia-3 benchmark. There, the larger models are better in both variants (4.44 compared with 4.59), and the differences in rank and top-5 accuracy almost disappear. The disadvantage of the larger frozen models therefore lies almost entirely in the opening, and an evaluation that skips the opening does not show it.

\begin{figure*}[t]
\begin{center}
\includegraphics[width=0.9\textwidth]{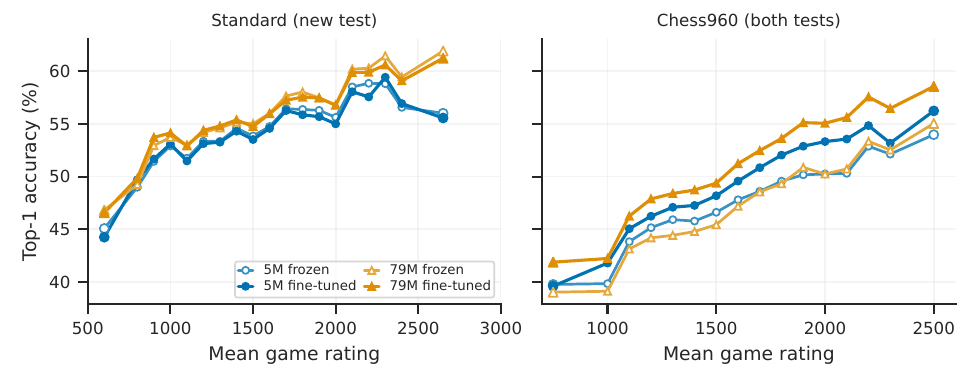}
\end{center}
\caption{Top-1 accuracy by mean game rating over all plies, counting every position equally. Left: our standard test. Right: both Chess960 tests pooled, in 100-point bins. Frozen models have open markers and lighter lines, and filled markers are models fine-tuned on 65,536 Chess960 games. End bins pool a wider rating range and contain fewer players. Standard and Chess960 ratings come from separate pools. Supplementary Figure~S2 shows the same comparison after the first 10 plies, as in Figure~2 of \citet{monroe2026chessformer}.}
\label{fig:rating-all}
\end{figure*}

Figure~\ref{fig:rating-all} shows the same comparison by rating. In standard chess, frozen 79M predicts better than frozen 5M across all ratings. In Chess960, it predicts worse at most ratings below about 1650, where most of the positions in our tests lie, and the two frozen models are close at higher ratings.
Fine-tuning improves both models at every rating, and the fine-tuned 79M model is the most accurate Chess960 model across the entire rating range.

The disadvantage also depends on how far the starting position is from the standard one. Following \citet{salant2025memory}, we measure this distance by the number of White pieces behind the pawns that stand on their standard squares. In plies 1--10 of the test with seen starting positions, the perplexity of frozen 79M is about twice that of frozen 5M (102\% higher) when none of these pieces stand on their standard square, but only 14\% higher when four or more do (Supplementary Table~S5). Larger models thus seem to rely more on regularities tied to the standard starting position, and this reliance costs them most when the starting position is far from the standard one.

\subsection{A few hundred Chess960 games close much of the gap, and larger models adapt best (RQ3)}
\label{sec:rq3}
\begin{figure*}[t]
\begin{center}
\includegraphics[width=0.9\textwidth]{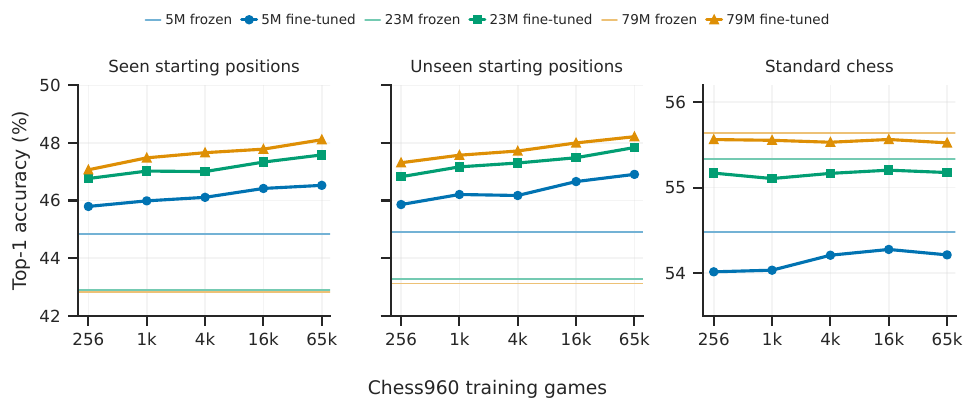}
\end{center}
\caption{Top-1 accuracy on the held-out tests as the number of Chess960 training games increases (log scale). Solid lines with markers are fine-tuned models. Thin horizontal lines are frozen models, whose accuracy does not depend on the training set size. The panels show the two Chess960 tests and our standard test. Values are equal-player means, so they differ from the position-weighted values in Table~\ref{tab:maia3-protocol}.}
\label{fig:learning-curve}
\end{figure*}

Figure~\ref{fig:learning-curve} shows top-1 accuracy on the held-out tests as the number of Chess960 training games grows from 256 to 65,536. Thin horizontal lines represent frozen models, and lines with markers represent fine-tuned models. Fine-tuning is highly sample-efficient. The first 256 games bring the largest step. On the test with seen starting positions, top-1 accuracy rises from 44.8\% to 45.8\% for 5M and from 42.8\% to 47.1\% for 79M. Each further fourfold increase in data adds less, and 65,536 games bring 5M to 46.5\% and 79M to 48.1\%. The gains are about as large on the test with unseen starting positions, which were absent from all training data. The models therefore learn to predict Chess960 moves in general rather than only for the starting positions they were trained on. Perplexity gives an intuitive sense of the size of these gains. On the test with seen starting positions, frozen 79M predicts the human move about as well as a model that always included it among 6.9 equally likely moves, and fine-tuned 79M about as well as one with 5.1.

Model size matters in the opposite direction after fine-tuning. Without fine-tuning, the largest model is the weakest Chess960 predictor. After fine-tuning, the larger models are better at every budget, and the difference between sizes is larger than the effect of more data: fine-tuned 79M with only 256 games already predicts Chess960 moves better than fine-tuned 5M with 65,536 games, 256 times as much data (47.1\% compared with 46.5\% on the test with seen starting positions and 47.3\% compared with 46.9\% on the test with unseen starting positions). The difference is small, about 2\% lower perplexity on both tests, but its paired 95\% interval excludes zero. To ensure this result does not depend on a single training run, we repeated the 79M run on 256 games with two additional random seeds. All three runs selected the checkpoint after 1,000 updates. Their top-1 accuracy differed by less than 0.1 percentage points, and all three predicted Chess960 better than fine-tuned 5M with 65,536 games on both tests. At 65,536 games, the perplexity of fine-tuned 79M is about 6\% lower than that of fine-tuned 5M on both tests, and that of fine-tuned 23M is about 4\% lower. The paired 95\% interval of the 79M difference excludes zero.

Forgetting is small on both standard-chess tests. After 65,536 games, top-1 accuracy falls by at most 0.3 percentage points on our standard test (Figure~\ref{fig:learning-curve}, player-weighted) and 0.6 points on Allie (Table~\ref{tab:maia3-protocol}, position-weighted). Whether larger models forget less \citep{ramasesh2022effect} remains unclear: perplexity increases by 1.3\%, 0.9\%, and 0.7\% for the three sizes on our standard test, but by similar, slightly larger amounts for all three sizes on Allie (1.9\% to 2.3\%). The larger losses on Allie may reflect its earlier collection period, although we could not confirm this. The retention of standard chess performance is aided by incorporating standard positions into every batch (Section~\ref{sec:rq3methods}).


\subsection{Chess960 remains slightly harder to predict}
\label{sec:remaining}
Fine-tuning closes much of the gap (Section~\ref{sec:rq3}), but Chess960 moves remain somewhat harder to predict than standard moves. Over all plies, fine-tuned 79M predicts 51.4\% of the moves on the test set with seen starting positions and 50.8\% on the test set with unseen starting positions, compared with 56.1\% on our standard test (Table~\ref{tab:maia3-protocol}). About half of this difference lies in the first 10 plies. When they are excluded, the same model predicts 54.8\% and 54.2\% of Chess960 moves, compared with 57.2\% of standard moves on our standard test and 56.6\% on the Allie benchmark, and close to the best standard-chess model, frozen 79M (57.3\% and 57.1\%). The difference between the variants then shrinks to about 2 to 3 percentage points. The same-player games show the same picture. In plies 11--20, the ratio of fine-tuned 79M is already at the level of the Stockfish-based baseline (Figure~\ref{fig:gap}b). Fine-tuning thus narrows the gap in the first 10 plies but does not close it, and these plies still account for much of the remaining difference. 


\section{Discussion}
\label{sec:discussion}

\paragraph{Starting-position-specific knowledge.} Our results are consistent with larger models relying more on regularities tied to the standard starting position. Their transfer disadvantage is concentrated in the opening and grows as the starting position becomes less familiar. Fine-tuning reduces this disadvantage: the adapted 79M model predicts the opening better than the 5M model at every level of similarity to the standard setup (Supplementary Table~S5). This finding is related to the human “memory premium” \citep{salant2025memory}, although we do not establish a common mechanism. It also illustrates how evaluations resembling the training distribution can overstate generalization \citep{recht2021do}. Excluding the first 10 plies, as in the Maia-3 benchmark, conceals the reversal in model-size rankings without eliminating the entire transfer gap (Figure \ref{fig:gap}b, Table \ref{tab:maia3-protocol}).

\paragraph{Scale helps after fine-tuning.}
Before fine-tuning, larger models transfer worse to Chess960, which runs against the common finding that models that are more accurate on their training distribution are also more accurate after a distribution shift \citep{miller2021accuracy}. After fine-tuning, the ordering returns to the expected one, and the largest model is also the most sample-efficient: with 256 Chess960 games, it predicts better than the smallest model with 65,536 games. This matches the observation that fine-tuning becomes more data-efficient as pretrained models grow \citep{hernandez2021scaling}. Poor transfer of a large pretrained model to a related setting, therefore, does not predict how well it adapts, and a small amount of data from the new setting can be worth more than a smaller, better-transferring model.

\paragraph{How close can fine-tuning get?}
The remaining difference between the variants (Section~\ref{sec:remaining}) should not be read as the amount of Chess960 prediction left to recover. Even a perfect probabilistic model has top-1 accuracy limited by how often players agree, and its perplexity reflects the variability of human choices. Chess960 positions do not offer more legal moves than standard positions. In fact, slightly fewer, as the uniform baseline shows (Figure~\ref{fig:gap}a). But in standard chess, many players follow the same well-known opening lines, which makes early moves unusually easy to predict, whereas in Chess960, players must choose among several reasonable moves from the first move. Part of the remaining difference may therefore reflect the players rather than the model. Another part is likely a limitation of our fine-tuning. The model was pretrained on far more standard games than the Chess960 games we use, the largest training set is seen only about once, and accuracy still improves between 16,384 and 65,536 training games (Figure~\ref{fig:learning-curve}). Separating these sources would require many players choosing from the same position, which rarely happens in Chess960.

\paragraph{Implications for game AI.}
Human-like opponents and coaching tools built on standard chess models should not be used unchanged in Chess960, especially in the opening. Our results suggest that a few hundred games from a new variant are enough to adapt such a model, provided the model is large. Evaluations of human-move models should also include the opening, where the differences between models are largest.

\section{Limitations and future work}
Like prior work on human-move prediction \citep{mcilroy2020maia1,tang2024maia2,monroe2026chessformer}, we use Lichess games and measure how well models predict human moves, rather than how strong or human-like they are as opponents. We fine-tune and test on blitz games, the time control used for Maia-3, and we perform limited tests on rapid and classical time controls.

Our results locate the disadvantage of the larger frozen models, in the first 10 plies and most for starting positions far from the standard setup, but they do not show what causes it. Explaining it would require examining what the models represent, for example with probes or interventions. The same-player comparison rests on 192 pairs of games from 93 players. Its intervals account for this, but finer splits, such as by game stage, are less precise. Individual starting positions can also differ in difficulty \citep{barthelemy2025complexity}, which our comparisons do not control for.

We fine-tune the full models. Future work could test parameter-efficient adaptation, such as training only the rating embeddings, the last layers, or low-rank adapters, which may reduce forgetting and help with the smallest budgets. Maia4All adapts only a player embedding and finds this better when very little data is available \citep{tang2026learning}. Evaluating fine-tuned models as opponents would show whether better prediction also leads to more human-like play.

\section{Conclusions}
We asked whether better prediction of human behavior in the training distribution carries over to a structured distribution shift, using Maia-3 and the same players in standard chess and Chess960. In this setting, it does not. Frozen Maia-3 predicts Chess960 moves clearly less well, above all in the opening, where memorized opening knowledge is less useful. Larger models predict standard chess better but Chess960 worse, and this reversal lies almost entirely in the first 10 plies. Standard human-move evaluations exclude these plies and therefore do not reveal it. Zero-shot transfer also does not predict adaptation. The largest model transfers worst but adapts best: fine-tuned on 256 Chess960 games, it outperforms the smallest model fine-tuned on 65,536 games. The improvements extend to new players and unseen starting positions at a small cost in standard chess, and after the opening, the fine-tuned largest model predicts Chess960 moves within about 2 to 3 percentage points of its standard-chess accuracy.

These results show that ranking models by in-distribution accuracy or by zero-shot transfer can give a different order than ranking them after a small amount of adaptation. They also show that an evaluation protocol that removes the most distribution-specific part of the data can hide such differences. We introduce our held-out test sets as a benchmark for studying these questions in human-move prediction beyond memorized openings.



\section*{Acknowledgment}
This work was partially funded by Project No.~TQ28000003, which is co-financed from the state budget by the Technology Agency of the Czech Republic under the SIGMA Programme.

The authors used AI assistants (Claude, Anthropic, and Codex, OpenAI) to write code, run experiments, and draft, edit, and review the manuscript. The authors checked all outputs and take full responsibility for the manuscript and its claims.

\bibliography{main}
\bibliographystyle{IEEEtranN}

\clearpage
\section*{Supplementary Material}
\setcounter{section}{0}\setcounter{table}{0}\setcounter{figure}{0}
\renewcommand{\thetable}{S\arabic{table}}
\renewcommand{\thefigure}{S\arabic{figure}}

\renewcommand{\thesection}{S\arabic{section}}

\section{Reproducibility details}
\label{app:repro}

This section gives the details needed to repeat the fine-tuning and the baseline. Table~\ref{tab:hyperparameters} lists the fine-tuning settings.

\paragraph{Data partitions.}
Players are assigned to training, validation, or test partitions by hashing their normalized usernames into 100 buckets (0--74 training, 75--89 validation, 90--99 test). Training and validation games are used only when both players fall into the same partition. No test player appears in any training or validation game. In the test with seen starting positions and the standard test, we score only the moves of test-partition players, while the opponent's moves remain part of the game history. The players of the test with unseen starting positions belong to the training partition of the hash split, but belonging to a partition does not mean being sampled into a data set, and none of these players appear in any of our training or validation games. In this test, we score the moves of both players. Chess960 starting positions are hashed in the same way, and 10 of the 100 buckets are held out for testing on unseen starting positions. The standard starting position is never held out.

\paragraph{Fine-tuning.}
For the 23M and 79M models, the learning rate was chosen from $10^{-6}$, $3\times10^{-6}$, and $10^{-5}$ using the 16,384-game budget. Each rate was trained for 20,000 updates. The best rates were continued to 60,000 updates, and $3\times10^{-6}$ gave the lowest Chess960 validation perplexity for both sizes. The 5M model uses the same rate, chosen in earlier pilot runs. The maximum number of updates for the 16,384- and 65,536-game runs was raised from 60,000 to 150,000 after we observed that the largest run had seen less than half of its training positions at 60,000 updates.

\paragraph{Castling mapping and rating inputs.}
We checked that neither choice creates the gap between the variants, measured by the same-player perplexity ratio (Section~III-D). Using the king-to-rook output for all castling moves, including those from the standard squares, changes the ratio of every model by at most 0.01. Standard and Chess960 ratings come from separate pools, so we also fixed the rating inputs of both players to 1500 in both variants. The ratios of frozen 5M, 23M, and 79M then fall from 1.62, 1.77, and 1.93 to 1.49, 1.65, and 1.79, and their order stays the same. Shifting the player's own rating by 200 points in either direction changes the ratios by at most 0.07.

\paragraph{Stockfish-based baseline.}
We use Stockfish~19 with one thread and a 16\,MiB hash table. Each legal move is searched separately for 100,000 nodes, with the hash table cleared before each search. A centipawn score $c$ is converted to an expected score $Q=1/(1+e^{-0.00368\,c})$, the curve that Lichess uses to convert engine evaluations into winning chances \citep{lichess_accuracy}, and a forced mate to 1 or 0. The probability of a move $a$ in position $s$ is $\exp(\lambda_r Q(s,a))/\sum_b \exp(\lambda_r Q(s,b))$, with one nonnegative sensitivity $\lambda_r$ for each of five rating bands ($<$1400, 1400--1599, 1600--1799, 1800--1999, $\geq$2000), fitted by maximum likelihood on 10,000 validation positions of one variant. Re-evaluating 500 paired positions per variant at 1,000,000 nodes changes the ratio of Chess960 to standard perplexity by less than 1\%.

\paragraph{Code and data.}
The training and evaluation code is available at \url{https://anonymous.4open.science/r/chess960-maia-code-5767/}. The held-out test sets, data manifests, and fine-tuned weights will be released after the review period (Section~\ref{app:benchmark}).


\begin{table*}[h]
\caption{Fine-tuning hyperparameters. All runs use the same recipe except for the maximum number of updates.}
\label{tab:hyperparameters}
\begin{center}
\small
\begin{tabular}{ll}
\toprule
\multicolumn{1}{c}{\bf \begin{tabular}[b]{@{}c@{}}Setting\end{tabular}} & \multicolumn{1}{c}{\bf \begin{tabular}[b]{@{}c@{}}Value\end{tabular}}
\\ \midrule
Parameters trained & All \\
Optimizer & AdamW, default betas and epsilon \\
Learning rate & $3\times10^{-6}$, constant, no warm-up or schedule \\
Weight decay & 0.01 \\
Batch & 32 positions: 24 Chess960 and 8 standard \\
Precision & float32, TF32 disabled \\
Random seeds & 7 (model and optimizer), 8 and 1008 (Chess960 and standard streams) \\
 & repeats of 79M with 256 games: 17, 18, 1018 and 27, 28, 1028 \\
Maximum number of updates & 60,000 (256 to 4,096 games), 150,000 (16,384 and 65,536 games) \\
Validation & updates 250, 500, 1,000, 1,500, 2,000, then every 2,000 \\
Validation data & 512 Chess960 and 512 standard blitz games \\
Retention limit & standard validation perplexity at most $e^{0.05}\approx1.05$ times the frozen value \\
\bottomrule
\end{tabular}
\end{center}
\end{table*}

\section{Benchmark}
\label{app:benchmark}

We introduce the three held-out test sets as a benchmark for predicting human moves when memorized opening theory is less useful. They will be released after the review period. The test with seen starting positions contains 6,144 Chess960 blitz games with 160,309 scored positions from 3,231 players. The test with unseen starting positions contains 4,096 games with 200,164 positions from 6,371 players and 103 starting positions that do not appear in any training set, and the standard test contains 6,144 standard blitz games with 189,113 positions from 5,672 players. No test player appears in the training or validation data. In the test with seen starting positions and the standard test, only the moves of test-partition players are scored, and the release marks which moves are scored. Following the release of the Allie test set \citep{zhang2025allie}, each game record contains the Lichess game identifier, the starting position, the moves, the time control, the per-move clock times, the ratings of both players, and the result, with usernames replaced by pseudonymous player identifiers. The identifiers are needed to compute player-weighted results and player-level intervals. We will also release the list of held-out starting positions, the training and validation game orders, the same-player games, and the fine-tuned weights of all models.

We recommend reporting top-1 accuracy and perplexity on all retained positions and, for comparison with Maia-3, after excluding the first 10 plies. Table~I gives reference results for the frozen and fine-tuned models under both protocols, counting every position equally, and Figure~4 gives player-weighted results. The data will be released under CC0, like the Lichess database, and the code and weights under the GNU AGPLv3, the license of Maia-3.

\section{Data sizes}

Table~\ref{tab:data} lists the size and role of every data set used in the paper. Section~III-C defines each set. The players in the blitz same-player games have a median Chess960 rating of 1562, close to that of our Chess960 tests (1500). Because the comparison stops at the end of the shorter game, plies 1--10 make up a slightly larger share of their positions than in the Chess960 tests (23\% compared with 20\%).

\begin{table*}[h]
\caption{Data used in this study. Positions are the scored player moves after the clock filter, and players are those whose moves are scored. For the same-player games, positions are counted per variant. The Allie row also excludes the first 10 plies.}
\label{tab:data}
\begin{center}
\small
\begin{tabular}{lllrrr}
\toprule
\multicolumn{1}{c}{\bf \begin{tabular}[b]{@{}c@{}}Set\end{tabular}} & \multicolumn{1}{c}{\bf \begin{tabular}[b]{@{}c@{}}Variant\end{tabular}} & \multicolumn{1}{c}{\bf \begin{tabular}[b]{@{}c@{}}Purpose\end{tabular}} & \multicolumn{1}{c}{\bf \begin{tabular}[b]{@{}c@{}}Games\end{tabular}} & \multicolumn{1}{c}{\bf \begin{tabular}[b]{@{}c@{}}Positions\end{tabular}} & \multicolumn{1}{c}{\bf \begin{tabular}[b]{@{}c@{}}Players\end{tabular}}
\\
\midrule
Same-player games, blitz & Both & RQ1, RQ2 & 192 pairs & 4,080 & 93 \\
Same-player games, rapid & Both & RQ1 & 162 pairs & 2,953 & 100 \\
Same-player games, classical & Both & RQ1 & 43 pairs & 912 & 33 \\
Training & Chess960 & RQ3 & 256--65,536 & 13,806--3,414,744 & \\
Standard training games & Standard & RQ3 & 8,192 & & \\
Validation & Both & RQ3 & 512 + 512 & & \\
Test, seen starting positions & Chess960 & RQ3 & 6,144 & 160,309 & 3,231 \\
Test, unseen starting positions & Chess960 & RQ3 & 4,096 & 200,164 & 6,371 \\
Standard test & Standard & RQ3 & 6,144 & 189,113 & 5,672 \\
Allie test & Standard & Comparison & 18,239 & 876,695 & \\
\bottomrule
\end{tabular}
\end{center}
\end{table*}

\section{Detailed results}

Unless stated otherwise, perplexity and accuracy values are equal-player means, and fine-tuned models use 65,536 Chess960 training games. This section gives the exact values behind the main-text figures and statements. Table~\ref{tab:rq1-matched} lists perplexity and top-1 accuracy of all predictors on the same-player blitz games, which Figure~2 summarizes as perplexity ratios. The top-1 values show the size reversal on the same players. The larger frozen models predict 55.7\% to 55.9\% of standard moves, compared with 54.4\% for frozen 5M, but only about 40\% of Chess960 moves, compared with 43.3\% for frozen 5M. After fine-tuning, the order of the sizes in Chess960 is reversed. The Stockfish-based baseline has perplexities of 11 to 15, about two to three times those of Maia-3, which is why its smaller gap cannot separate the players from the model.

\begin{table*}[h]
\caption{All predictors on the same-player blitz games (192 pairs from 93 players). Perplexity is the equal-player mean, and lower is better. The ratio is the Chess960 perplexity to the standard perplexity. The Stockfish baselines are fitted on standard or on Chess960 validation positions. Top-1 accuracy is not reported for the baselines.}
\label{tab:rq1-matched}
\begin{center}
\small
\begin{tabular}{lrrrrr}
\toprule
\multicolumn{1}{c}{\bf \begin{tabular}[b]{@{}c@{}}
Predictor\end{tabular}} & \multicolumn{1}{c}{\bf \begin{tabular}[b]{@{}c@{}}Standard\\ perplexity\end{tabular}} & \multicolumn{1}{c}{\bf \begin{tabular}[b]{@{}c@{}}Chess960\\ perplexity\end{tabular}} & \multicolumn{1}{c}{\bf \begin{tabular}[b]{@{}c@{}}Ratio\end{tabular}} & \multicolumn{1}{c}{\bf \begin{tabular}[b]{@{}c@{}}Standard\\ top-1\end{tabular}} & \multicolumn{1}{c}{\bf \begin{tabular}[b]{@{}c@{}}Chess960\\ top-1\end{tabular}}
\\
\midrule
Uniform over legal moves & 28.94 & 26.35 & 0.91 & -- & -- \\
Stockfish, standard-fitted & 11.37 & 14.74 & 1.30 & -- & -- \\
Stockfish, Chess960-fitted & 11.57 & 14.69 & 1.27 & -- & -- \\
\midrule
Frozen 5M & 4.01 & 6.50 & 1.62 & 54.4\% & 43.3\% \\
Frozen 23M & 3.92 & 6.93 & 1.77 & 55.7\% & 40.4\% \\
Frozen 79M & 3.88 & 7.48 & 1.93 & 55.9\% & 40.3\% \\
\midrule
Fine-tuned 5M & 4.06 & 5.77 & 1.42 & 53.8\% & 43.7\% \\
Fine-tuned 23M & 3.98 & 5.53 & 1.39 & 55.9\% & 45.0\% \\
Fine-tuned 79M & 3.92 & 5.42 & 1.38 & 56.5\% & 45.8\% \\
\bottomrule
\end{tabular}
\end{center}
\end{table*}

\section{Same-player comparison at other time controls}

The main text uses blitz games, the time control of Maia-3. Table~\ref{tab:rq1-speeds} extends the same-player comparison to rapid and classical games for all predictors, to check whether the results depend on the time control. They do not. At all three time controls, the gap of the frozen models grows with model size and is larger than that of the Stockfish-based baseline, and the uniform baseline has a ratio slightly below 1 (0.88 to 0.92), because Chess960 positions offer slightly fewer legal moves on average. Fine-tuning, which uses only blitz games, reduces the gap across all time controls and brings the three model sizes to about the same level. The classical sample has only 43 game pairs, so its ratios are imprecise, and the ratios of the Stockfish-based baseline are not clearly above 1 there. Because the players and games differ between time controls, the differences between the columns should not be read as an effect of thinking time.
\begin{table*}[t]
\caption{Ratio of Chess960 to standard perplexity on the same-player games at three time controls. The ratio is defined as in Figure 2. Fine-tuned models use 65,536 Chess960 blitz games. The Stockfish baselines use the rating-band parameters fitted for blitz.}
\label{tab:rq1-speeds}
\begin{center}
\small
\begin{tabular}{lrrr}
\toprule
& \multicolumn{1}{c}{\bf Blitz} & \multicolumn{1}{c}{\bf Rapid} & \multicolumn{1}{c}{\bf Classical} \\
\multicolumn{1}{c}{\bf Predictor} & \multicolumn{1}{c}{93 players, 192 pairs} & \multicolumn{1}{c}{100 players, 162 pairs} & \multicolumn{1}{c}{33 players, 43 pairs} \\
\midrule
Uniform over legal moves & 0.91 & 0.92 & 0.88 \\
Stockfish, standard-fitted & 1.30 & 1.23 & 1.14 \\
Stockfish, Chess960-fitted & 1.27 & 1.19 & 1.12 \\
\midrule
Frozen 5M & 1.62 & 1.68 & 1.44 \\
Frozen 23M & 1.77 & 2.07 & 1.72 \\
Frozen 79M & 1.93 & 2.18 & 1.92 \\
\midrule
Fine-tuned 5M & 1.42 & 1.53 & 1.23 \\
Fine-tuned 23M & 1.39 & 1.51 & 1.23 \\
Fine-tuned 79M & 1.38 & 1.50 & 1.24 \\
\bottomrule
\end{tabular}
\end{center}
\end{table*}

\section{Similarity to the standard starting position}

Table~\ref{tab:similarity} relates prediction in the first 10 plies to how similar a starting position is to the standard setup. As in \citet{salant2025memory}, similarity is the number of White pieces behind the pawns that stand on their standard squares. All frozen models predict the opening better when the starting position is closer to the standard setup, but the effect is much stronger for the larger models. On the test with seen starting positions, the perplexity of frozen 5M falls from 10.7 to 8.6 between the least and the most similar starting positions, whereas that of frozen 79M falls from 21.6 to 9.8. The excess perplexity of frozen 79M over frozen 5M thus shrinks from about 90--100\% for starting positions with no piece on its standard square to 8--14\% for the most similar ones. After fine-tuning, the larger model's disadvantage disappears. Fine-tuned 79M is 3--5\% better than fine-tuned 5M in every bin of both tests, and the fine-tuned perplexities change little across bins. The highest bin of the test with seen starting positions includes 10 games from the standard starting position.

\begin{table*}[h]
\caption{Perplexity in plies 1--10 by similarity to the standard starting position, measured as the number of White pieces behind the pawns that stand on their standard squares. The last two columns show the perplexity of 79M as a percentage above that of 5M, for both frozen and fine-tuned models. Negative values mean 79M is better. The top bin holds positions with 4 to 8 such pieces, or 4 to 6 on the test with unseen starting positions.}
\label{tab:similarity}
\begin{center}
\small
\setlength{\tabcolsep}{3.5pt}
\begin{tabular}{lrrrrrrrrr}
\toprule
& & \multicolumn{3}{c}{\bf Frozen} & \multicolumn{3}{c}{\bf Fine-tuned} & \multicolumn{2}{c}{\bf 79M vs.\ 5M} \\
\multicolumn{1}{c}{\bf \begin{tabular}[b]{@{}c@{}}Similarity\end{tabular}} & \multicolumn{1}{c}{\bf \begin{tabular}[b]{@{}c@{}}Games /\\ starting positions\end{tabular}} & \multicolumn{1}{c}{\bf \begin{tabular}[b]{@{}c@{}}5M\end{tabular}} & \multicolumn{1}{c}{\bf \begin{tabular}[b]{@{}c@{}}23M\end{tabular}} & \multicolumn{1}{c}{\bf \begin{tabular}[b]{@{}c@{}}79M\end{tabular}} & \multicolumn{1}{c}{\bf \begin{tabular}[b]{@{}c@{}}5M\end{tabular}} & \multicolumn{1}{c}{\bf \begin{tabular}[b]{@{}c@{}}23M\end{tabular}} & \multicolumn{1}{c}{\bf \begin{tabular}[b]{@{}c@{}}79M\end{tabular}} & \multicolumn{1}{c}{\bf \begin{tabular}[b]{@{}c@{}}Frozen\end{tabular}} & \multicolumn{1}{c}{\bf \begin{tabular}[b]{@{}c@{}}Fine-tuned\end{tabular}}
\\
\midrule
\multicolumn{10}{l}{\it Seen starting positions} \\
\midrule
0 & 614 / 87 & 10.69 & 16.01 & 21.59 & 7.65 & 7.49 & 7.46 & +102\% & $-$3\% \\
1 & 1,652 / 221 & 10.47 & 14.52 & 18.98 & 7.77 & 7.54 & 7.46 & +81\% & $-$4\% \\
2 & 1,845 / 256 & 9.86 & 12.99 & 15.91 & 7.74 & 7.52 & 7.46 & +61\% & $-$4\% \\
3 & 1,175 / 169 & 9.17 & 11.45 & 13.16 & 7.27 & 7.13 & 6.99 & +44\% & $-$4\% \\
$\geq$4 & 858 / 124 & 8.57 & 9.45 & 9.78 & 6.94 & 6.70 & 6.63 & +14\% & $-$5\% \\
\\[-6pt]
\multicolumn{10}{l}{\it Unseen starting positions} \\
\midrule
0 & 327 / 8 & 10.70 & 15.36 & 20.26 & 7.76 & 7.65 & 7.53 & +89\% & $-$3\% \\
1 & 1,211 / 32 & 10.63 & 14.92 & 18.99 & 8.16 & 7.98 & 7.83 & +79\% & $-$4\% \\
2 & 1,147 / 28 & 9.95 & 13.24 & 16.64 & 7.84 & 7.64 & 7.53 & +67\% & $-$4\% \\
3 & 739 / 19 & 9.74 & 11.86 & 13.83 & 7.77 & 7.59 & 7.50 & +42\% & $-$3\% \\
$\geq$4 & 672 / 16 & 8.44 & 9.03 & 9.09 & 7.01 & 6.84 & 6.71 & +8\% & $-$4\% \\
\bottomrule
\end{tabular}
\end{center}
\end{table*}

\section{Castling}
\label{app:castling}

\begin{figure}[h]
\begin{center}
\includegraphics[width=\columnwidth]{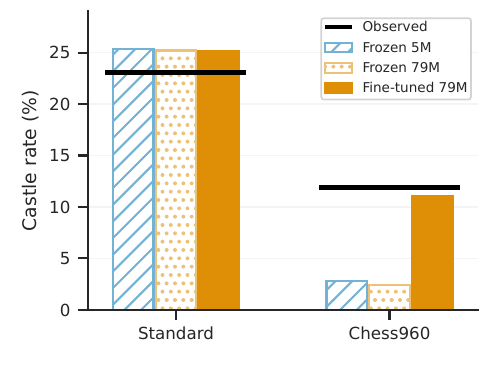}
\end{center}
\caption{Mean predicted probability of castling in positions where castling is legal (bars), against the observed castling rate (black lines), on the same-player blitz games. Fine-tuned 79M uses 65,536 Chess960 games.}
\label{fig:castling}
\end{figure}

Figure~\ref{fig:castling} shows how often the models predict castling on the same-player blitz games, in positions where castling is legal, compared with how often players castle (Section~IV-B).

\section{Accuracy by game rating}
\label{app:rating}

\begin{figure*}[h]
\begin{center}
\includegraphics[width=0.95\textwidth]{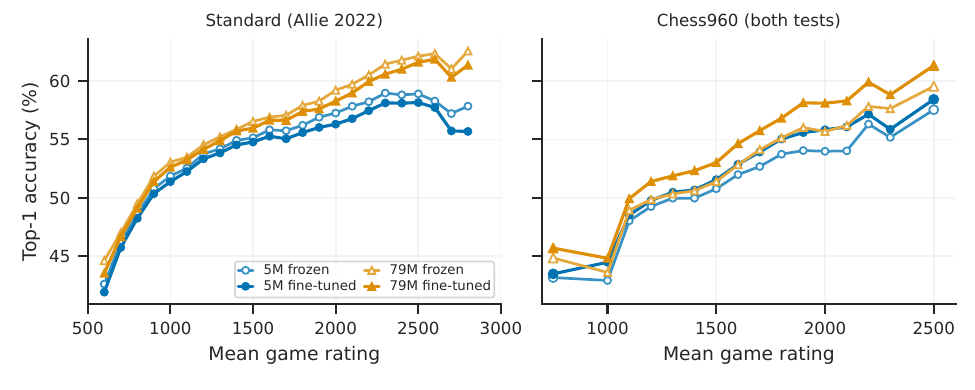}
\end{center}
\caption{Top-1 accuracy by mean game rating, excluding the first 10 plies and counting every position equally, as in Figure 2 of \citet{monroe2026chessformer}. Left: the Allie standard-chess test. Right: both Chess960 tests pooled, in 100-point bins. Frozen models have open markers and lighter lines, and filled markers are models fine-tuned on 65,536 Chess960 games. End bins pool a wider rating range and contain fewer players. Standard and Chess960 ratings come from separate pools. Figure~3 shows all plies.}
\label{fig:rating}
\end{figure*}

Figure~\ref{fig:rating} follows Figure~2 of \citet{monroe2026chessformer} and shows top-1 accuracy by the mean rating of the two players, after the first 10 plies. In Chess960, fine-tuned 79M predicts moves better than both frozen models at every rating, and its advantage grows with rating, as \citet{monroe2026chessformer} found for larger models in standard chess. In standard chess, fine-tuned 79M stays slightly below frozen 79M at all ratings, which reflects the small loss from fine-tuning. Fine-tuned 5M shows the same pattern relative to frozen 5M. Plotted separately, the two Chess960 tests show the same pattern. About 10\% of the Chess960 ratings in our tests are exactly 1500, which is probably the starting rating of players new to Chess960. Leaving out these games changes no rating bin by more than 1 percentage point.

\end{document}